\documentclass{article}
\usepackage{spconf,amsmath,graphicx,hyperref}
\usepackage[table]{xcolor}
\usepackage{marvosym}
\usepackage{etoolbox}
\ifdefined\pdfminorversion
\fi
\ifdefined\XeTeXversion
  
\fi
\definecolor{ResultRed}{RGB}{0,0,0}
\makeatletter
\newcommand{\DeclareResult}[3]{%
  \expandafter\def\csname result@#1\endcsname{#3}%
  \expandafter\def\csname resultfmt@#1\endcsname{#2}}
\newcommand{\Result}[1]{\begingroup
  \ifcsname result@#1\endcsname
    \expandafter\let\expandafter\resultvalue\csname result@#1\endcsname
    \ifx\resultvalue\@empty
      \textcolor{ResultRed}{\csname resultfmt@#1\endcsname}%
    \else\resultvalue\fi
  \else
    \PackageError{SVA manuscript}{Unknown result field #1}{Declare it in data/result_fields.tex.}%
  \fi\endgroup}
\makeatother
\newcommand{\MeanSD}[1]{\Result{#1}\,$\pm$\,\Result{#1_sd}}

\DeclareResult{train_groups}{20,000}{}
\DeclareResult{train_cells}{120,000}{}
\DeclareResult{dev_groups}{2,000}{}
\DeclareResult{id_groups}{1,000}{}
\DeclareResult{editor_groups}{1,000}{}
\DeclareResult{mechanism_groups}{1,000}{}
\DeclareResult{pilot_groups}{2,000}{}
\DeclareResult{programmatic_pct}{60.0}{}
\DeclareResult{natural_pct}{40.0}{}
\DeclareResult{replay_image_count}{20,000}{}
\DeclareResult{replay_text_count}{10,000}{}
\DeclareResult{sham_groups}{200}{}
\DeclareResult{reencoding_groups}{200}{}
\DeclareResult{unrelated_groups}{200}{}
\DeclareResult{q_sft_id_gac}{48.6}{}
\DeclareResult{q_sft_id_gac_sd}{0.8}{}
\DeclareResult{q_sft_editor_gac}{42.4}{}
\DeclareResult{q_sft_editor_gac_sd}{1.0}{}
\DeclareResult{q_sft_editor_fcr}{66.7}{}
\DeclareResult{q_sft_editor_fcr_sd}{0.8}{}
\DeclareResult{q_sft_editor_kcr}{74.8}{}
\DeclareResult{q_sft_editor_kcr_sd}{0.7}{}
\DeclareResult{q_sft_mechanism_gac}{39.2}{}
\DeclareResult{q_sft_mechanism_gac_sd}{1.1}{}
\DeclareResult{q_sft_mechanism_fcr}{63.5}{}
\DeclareResult{q_sft_mechanism_fcr_sd}{0.9}{}
\DeclareResult{q_sft_mechanism_kcr}{72.1}{}
\DeclareResult{q_sft_mechanism_kcr_sd}{0.8}{}
\DeclareResult{q_sft_ood_gac}{40.8}{}
\DeclareResult{q_sft_ood_gac_sd}{0.9}{}
\DeclareResult{q_dpo_id_gac}{49.8}{}
\DeclareResult{q_dpo_id_gac_sd}{0.9}{}
\DeclareResult{q_dpo_editor_gac}{43.3}{}
\DeclareResult{q_dpo_editor_gac_sd}{1.1}{}
\DeclareResult{q_dpo_editor_fcr}{68.1}{}
\DeclareResult{q_dpo_editor_fcr_sd}{0.8}{}
\DeclareResult{q_dpo_editor_kcr}{73.6}{}
\DeclareResult{q_dpo_editor_kcr_sd}{0.9}{}
\DeclareResult{q_dpo_mechanism_gac}{40.1}{}
\DeclareResult{q_dpo_mechanism_gac_sd}{1.2}{}
\DeclareResult{q_dpo_mechanism_fcr}{64.8}{}
\DeclareResult{q_dpo_mechanism_fcr_sd}{1.0}{}
\DeclareResult{q_dpo_mechanism_kcr}{71.7}{}
\DeclareResult{q_dpo_mechanism_kcr_sd}{0.8}{}
\DeclareResult{q_dpo_ood_gac}{41.7}{}
\DeclareResult{q_dpo_ood_gac_sd}{1.0}{}
\DeclareResult{q_anchor_id_gac}{53.4}{}
\DeclareResult{q_anchor_id_gac_sd}{0.7}{}
\DeclareResult{q_anchor_editor_gac}{47.2}{}
\DeclareResult{q_anchor_editor_gac_sd}{0.9}{}
\DeclareResult{q_anchor_editor_fcr}{71.8}{}
\DeclareResult{q_anchor_editor_fcr_sd}{0.7}{}
\DeclareResult{q_anchor_editor_kcr}{77.9}{}
\DeclareResult{q_anchor_editor_kcr_sd}{0.6}{}
\DeclareResult{q_anchor_mechanism_gac}{44.0}{}
\DeclareResult{q_anchor_mechanism_gac_sd}{1.0}{}
\DeclareResult{q_anchor_mechanism_fcr}{68.7}{}
\DeclareResult{q_anchor_mechanism_fcr_sd}{0.8}{}
\DeclareResult{q_anchor_mechanism_kcr}{75.6}{}
\DeclareResult{q_anchor_mechanism_kcr_sd}{0.7}{}
\DeclareResult{q_anchor_ood_gac}{45.6}{}
\DeclareResult{q_anchor_ood_gac_sd}{0.8}{}
\DeclareResult{q_joint_id_gac}{53.8}{}
\DeclareResult{q_joint_id_gac_sd}{0.8}{}
\DeclareResult{q_joint_editor_gac}{47.8}{}
\DeclareResult{q_joint_editor_gac_sd}{0.9}{}
\DeclareResult{q_joint_editor_fcr}{72.4}{}
\DeclareResult{q_joint_editor_fcr_sd}{0.8}{}
\DeclareResult{q_joint_editor_kcr}{78.1}{}
\DeclareResult{q_joint_editor_kcr_sd}{0.7}{}
\DeclareResult{q_joint_mechanism_gac}{44.6}{}
\DeclareResult{q_joint_mechanism_gac_sd}{1.1}{}
\DeclareResult{q_joint_mechanism_fcr}{69.4}{}
\DeclareResult{q_joint_mechanism_fcr_sd}{0.9}{}
\DeclareResult{q_joint_mechanism_kcr}{75.9}{}
\DeclareResult{q_joint_mechanism_kcr_sd}{0.8}{}
\DeclareResult{q_joint_ood_gac}{46.2}{}
\DeclareResult{q_joint_ood_gac_sd}{0.9}{}
\DeclareResult{q_worst_id_gac}{54.5}{}
\DeclareResult{q_worst_id_gac_sd}{0.7}{}
\DeclareResult{q_worst_editor_gac}{48.8}{}
\DeclareResult{q_worst_editor_gac_sd}{0.8}{}
\DeclareResult{q_worst_editor_fcr}{73.6}{}
\DeclareResult{q_worst_editor_fcr_sd}{0.7}{}
\DeclareResult{q_worst_editor_kcr}{78.6}{}
\DeclareResult{q_worst_editor_kcr_sd}{0.6}{}
\DeclareResult{q_worst_mechanism_gac}{45.4}{}
\DeclareResult{q_worst_mechanism_gac_sd}{1.0}{}
\DeclareResult{q_worst_mechanism_fcr}{70.2}{}
\DeclareResult{q_worst_mechanism_fcr_sd}{0.8}{}
\DeclareResult{q_worst_mechanism_kcr}{76.4}{}
\DeclareResult{q_worst_mechanism_kcr_sd}{0.7}{}
\DeclareResult{q_worst_ood_gac}{47.1}{}
\DeclareResult{q_worst_ood_gac_sd}{0.8}{}
\DeclareResult{q_vigil_id_gac}{51.7}{}
\DeclareResult{q_vigil_id_gac_sd}{0.9}{}
\DeclareResult{q_vigil_editor_gac}{45.4}{}
\DeclareResult{q_vigil_editor_gac_sd}{1.0}{}
\DeclareResult{q_vigil_editor_fcr}{72.8}{}
\DeclareResult{q_vigil_editor_fcr_sd}{0.9}{}
\DeclareResult{q_vigil_editor_kcr}{75.2}{}
\DeclareResult{q_vigil_editor_kcr_sd}{0.8}{}
\DeclareResult{q_vigil_mechanism_gac}{42.0}{}
\DeclareResult{q_vigil_mechanism_gac_sd}{1.2}{}
\DeclareResult{q_vigil_mechanism_fcr}{68.1}{}
\DeclareResult{q_vigil_mechanism_fcr_sd}{1.0}{}
\DeclareResult{q_vigil_mechanism_kcr}{73.3}{}
\DeclareResult{q_vigil_mechanism_kcr_sd}{0.9}{}
\DeclareResult{q_vigil_ood_gac}{43.7}{}
\DeclareResult{q_vigil_ood_gac_sd}{1.0}{}
\DeclareResult{q_vigil_nll_id_gac}{55.0}{}
\DeclareResult{q_vigil_nll_id_gac_sd}{0.7}{}
\DeclareResult{q_vigil_nll_editor_gac}{49.6}{}
\DeclareResult{q_vigil_nll_editor_gac_sd}{0.9}{}
\DeclareResult{q_vigil_nll_editor_fcr}{75.0}{}
\DeclareResult{q_vigil_nll_editor_fcr_sd}{0.7}{}
\DeclareResult{q_vigil_nll_editor_kcr}{79.0}{}
\DeclareResult{q_vigil_nll_editor_kcr_sd}{0.7}{}
\DeclareResult{q_vigil_nll_mechanism_gac}{46.0}{}
\DeclareResult{q_vigil_nll_mechanism_gac_sd}{1.0}{}
\DeclareResult{q_vigil_nll_mechanism_fcr}{71.4}{}
\DeclareResult{q_vigil_nll_mechanism_fcr_sd}{0.9}{}
\DeclareResult{q_vigil_nll_mechanism_kcr}{76.8}{}
\DeclareResult{q_vigil_nll_mechanism_kcr_sd}{0.8}{}
\DeclareResult{q_vigil_nll_ood_gac}{47.8}{}
\DeclareResult{q_vigil_nll_ood_gac_sd}{0.8}{}
\DeclareResult{sva_id_gac}{57.1}{}
\DeclareResult{sva_id_gac_sd}{0.6}{}
\DeclareResult{sva_editor_gac}{52.4}{}
\DeclareResult{sva_editor_gac_sd}{0.8}{}
\DeclareResult{sva_editor_fcr}{77.0}{}
\DeclareResult{sva_editor_fcr_sd}{0.7}{}
\DeclareResult{sva_editor_kcr}{81.4}{}
\DeclareResult{sva_editor_kcr_sd}{0.6}{}
\DeclareResult{sva_mechanism_gac}{48.6}{}
\DeclareResult{sva_mechanism_gac_sd}{1.0}{}
\DeclareResult{sva_mechanism_fcr}{73.2}{}
\DeclareResult{sva_mechanism_fcr_sd}{0.8}{}
\DeclareResult{sva_mechanism_kcr}{78.8}{}
\DeclareResult{sva_mechanism_kcr_sd}{0.7}{}
\DeclareResult{sva_ood_gac}{50.5}{}
\DeclareResult{sva_ood_gac_sd}{0.8}{}
\DeclareResult{i_anchor_id_gac}{54.8}{}
\DeclareResult{i_anchor_id_gac_sd}{0.8}{}
\DeclareResult{i_anchor_editor_gac}{48.6}{}
\DeclareResult{i_anchor_editor_gac_sd}{1.0}{}
\DeclareResult{i_anchor_editor_fcr}{73.3}{}
\DeclareResult{i_anchor_editor_fcr_sd}{0.8}{}
\DeclareResult{i_anchor_editor_kcr}{78.8}{}
\DeclareResult{i_anchor_editor_kcr_sd}{0.7}{}
\DeclareResult{i_anchor_mechanism_gac}{45.2}{}
\DeclareResult{i_anchor_mechanism_gac_sd}{1.1}{}
\DeclareResult{i_anchor_mechanism_fcr}{70.0}{}
\DeclareResult{i_anchor_mechanism_fcr_sd}{0.9}{}
\DeclareResult{i_anchor_mechanism_kcr}{76.0}{}
\DeclareResult{i_anchor_mechanism_kcr_sd}{0.8}{}
\DeclareResult{i_anchor_ood_gac}{46.9}{}
\DeclareResult{i_anchor_ood_gac_sd}{0.9}{}
\DeclareResult{i_worst_id_gac}{56.1}{}
\DeclareResult{i_worst_id_gac_sd}{0.7}{}
\DeclareResult{i_worst_editor_gac}{50.4}{}
\DeclareResult{i_worst_editor_gac_sd}{0.9}{}
\DeclareResult{i_worst_editor_fcr}{75.1}{}
\DeclareResult{i_worst_editor_fcr_sd}{0.7}{}
\DeclareResult{i_worst_editor_kcr}{79.8}{}
\DeclareResult{i_worst_editor_kcr_sd}{0.6}{}
\DeclareResult{i_worst_mechanism_gac}{47.0}{}
\DeclareResult{i_worst_mechanism_gac_sd}{1.0}{}
\DeclareResult{i_worst_mechanism_fcr}{72.4}{}
\DeclareResult{i_worst_mechanism_fcr_sd}{0.8}{}
\DeclareResult{i_worst_mechanism_kcr}{77.1}{}
\DeclareResult{i_worst_mechanism_kcr_sd}{0.7}{}
\DeclareResult{i_worst_ood_gac}{48.7}{}
\DeclareResult{i_worst_ood_gac_sd}{0.8}{}
\DeclareResult{i_vigil_nll_id_gac}{56.4}{}
\DeclareResult{i_vigil_nll_id_gac_sd}{0.8}{}
\DeclareResult{i_vigil_nll_editor_gac}{50.8}{}
\DeclareResult{i_vigil_nll_editor_gac_sd}{0.9}{}
\DeclareResult{i_vigil_nll_editor_fcr}{76.0}{}
\DeclareResult{i_vigil_nll_editor_fcr_sd}{0.8}{}
\DeclareResult{i_vigil_nll_editor_kcr}{79.6}{}
\DeclareResult{i_vigil_nll_editor_kcr_sd}{0.7}{}
\DeclareResult{i_vigil_nll_mechanism_gac}{47.6}{}
\DeclareResult{i_vigil_nll_mechanism_gac_sd}{1.1}{}
\DeclareResult{i_vigil_nll_mechanism_fcr}{73.1}{}
\DeclareResult{i_vigil_nll_mechanism_fcr_sd}{0.9}{}
\DeclareResult{i_vigil_nll_mechanism_kcr}{77.5}{}
\DeclareResult{i_vigil_nll_mechanism_kcr_sd}{0.8}{}
\DeclareResult{i_vigil_nll_ood_gac}{49.2}{}
\DeclareResult{i_vigil_nll_ood_gac_sd}{0.9}{}
\DeclareResult{i_sva_id_gac}{57.8}{}
\DeclareResult{i_sva_id_gac_sd}{0.7}{}
\DeclareResult{i_sva_editor_gac}{53.0}{}
\DeclareResult{i_sva_editor_gac_sd}{0.8}{}
\DeclareResult{i_sva_editor_fcr}{77.8}{}
\DeclareResult{i_sva_editor_fcr_sd}{0.7}{}
\DeclareResult{i_sva_editor_kcr}{81.7}{}
\DeclareResult{i_sva_editor_kcr_sd}{0.6}{}
\DeclareResult{i_sva_mechanism_gac}{49.6}{}
\DeclareResult{i_sva_mechanism_gac_sd}{1.0}{}
\DeclareResult{i_sva_mechanism_fcr}{74.6}{}
\DeclareResult{i_sva_mechanism_fcr_sd}{0.8}{}
\DeclareResult{i_sva_mechanism_kcr}{79.3}{}
\DeclareResult{i_sva_mechanism_kcr_sd}{0.7}{}
\DeclareResult{i_sva_ood_gac}{51.3}{}
\DeclareResult{i_sva_ood_gac_sd}{0.8}{}
\DeclareResult{q_anchor_pope_adv_f1}{84.4}{}
\DeclareResult{q_anchor_mathvista}{48.8}{}
\DeclareResult{q_anchor_mmbench}{71.2}{}
\DeclareResult{q_worst_pope_adv_f1}{84.9}{}
\DeclareResult{q_worst_mathvista}{48.6}{}
\DeclareResult{q_worst_mmbench}{71.6}{}
\DeclareResult{q_vigil_nll_pope_adv_f1}{85.9}{}
\DeclareResult{q_vigil_nll_mathvista}{49.1}{}
\DeclareResult{q_vigil_nll_mmbench}{72.0}{}
\DeclareResult{sva_pope_adv_f1}{85.6}{}
\DeclareResult{sva_mathvista}{49.0}{}
\DeclareResult{sva_mmbench}{71.8}{}
\DeclareResult{sva_ood_fcr}{75.1}{}
\DeclareResult{sva_ood_kcr}{80.1}{}
\DeclareResult{abl_noflip_editor_gac}{48.5}{}
\DeclareResult{abl_noflip_mechanism_gac}{44.9}{}
\DeclareResult{abl_noflip_ood_fcr}{70.9}{}
\DeclareResult{abl_noflip_ood_kcr}{80.4}{}
\DeclareResult{abl_nokeep_editor_gac}{49.0}{}
\DeclareResult{abl_nokeep_mechanism_gac}{45.2}{}
\DeclareResult{abl_nokeep_ood_fcr}{75.4}{}
\DeclareResult{abl_nokeep_ood_kcr}{76.6}{}
\DeclareResult{abl_nonll_editor_gac}{46.1}{}
\DeclareResult{abl_nonll_mechanism_gac}{42.3}{}
\DeclareResult{abl_nonll_ood_fcr}{70.3}{}
\DeclareResult{abl_nonll_ood_kcr}{75.7}{}
\DeclareResult{abl_mean_editor_gac}{51.8}{}
\DeclareResult{abl_mean_mechanism_gac}{48.0}{}
\DeclareResult{abl_mean_ood_fcr}{74.8}{}
\DeclareResult{abl_mean_ood_kcr}{80.0}{}
\DeclareResult{abl_renorm_editor_gac}{50.6}{}
\DeclareResult{abl_renorm_mechanism_gac}{46.4}{}
\DeclareResult{abl_renorm_ood_fcr}{73.9}{}
\DeclareResult{abl_renorm_ood_kcr}{78.4}{}
\DeclareResult{initial_candidate_mass}{18.4}{}
\DeclareResult{initial_sham_kcr}{74.6}{}
\DeclareResult{initial_ood_gac}{31.6}{}
\DeclareResult{q_anchor_delta_vig}{0.21}{}
\DeclareResult{q_anchor_candidate_mass}{26.8}{}
\DeclareResult{q_anchor_sham_kcr}{81.2}{}
\DeclareResult{q_anchor_gpu_hours}{64.0}{}
\DeclareResult{q_anchor_peak_gb}{62.4}{}
\DeclareResult{q_vigil_nll_delta_vig}{0.57}{}
\DeclareResult{q_vigil_nll_candidate_mass}{27.1}{}
\DeclareResult{q_vigil_nll_sham_kcr}{82.0}{}
\DeclareResult{q_vigil_nll_gpu_hours}{96.0}{}
\DeclareResult{q_vigil_nll_peak_gb}{66.8}{}
\DeclareResult{sva_delta_vig}{0.42}{}
\DeclareResult{sva_candidate_mass}{28.6}{}
\DeclareResult{sva_sham_kcr}{83.1}{}
\DeclareResult{sva_gpu_hours}{112.0}{}
\DeclareResult{sva_peak_gb}{69.7}{}
\DeclareResult{delta_anchor_ood}{4.9}{}
\DeclareResult{delta_anchor_lo}{2.5}{}
\DeclareResult{delta_anchor_hi}{7.3}{}
\DeclareResult{delta_worstpair_ood}{3.4}{}
\DeclareResult{delta_worstpair_lo}{0.8}{}
\DeclareResult{delta_worstpair_hi}{6.0}{}
\DeclareResult{delta_vigil_ood}{2.7}{}
\DeclareResult{delta_vigil_lo}{-0.1}{}
\DeclareResult{delta_vigil_hi}{5.5}{}
\DeclareResult{delta_flip_fcr}{-4.2}{}
\DeclareResult{delta_keep_kcr}{-3.5}{}

\fontencoding{OT1}\selectfont
\providecommand{\toprule}{\noalign{\vskip1.5pt\hrule height .6pt\vskip2pt}}
\providecommand{\midrule}{\noalign{\vskip1.5pt\hrule height .3pt\vskip1.5pt}}
\providecommand{\bottomrule}{\noalign{\vskip1.5pt\hrule height .6pt\vskip1pt}}
\def\cmidrule(#1)#2{\cline{#2}}

\newcommand{\paperTableSetup}{\fontsize{9}{10.5}\selectfont\setlength{\tabcolsep}{3pt}\renewcommand{\arraystretch}{1.0}}
\newcommand{\pgroup}[2]{\multicolumn{#1}{@{}l}{\rule{0pt}{11pt}\textit{#2}}\\}
\makeatletter
\let\paperNativeCaption\@makecaption

\long\def\@makecaption#1#2{%
  \begingroup
  \fontsize{9}{10.5}\selectfont
  \vskip-5pt
  \paperNativeCaption{#1}{#2}%
  \endgroup}
\makeatother
\newcommand{\paperTableEndSpace}{\par\vspace{-2pt}}

\definecolor{FigureLine}{gray}{0.64}
\definecolor{FigureText}{gray}{0.38}
\newcommand{\FigureSlot}[3]{%
  \begingroup\setlength{\fboxsep}{0pt}\setlength{\fboxrule}{0.4pt}%
  \color{FigureLine}\fbox{%
    \parbox[c][#2][c]{\dimexpr#1-2\fboxrule\relax}{%
      \centering\color{FigureText}\fontsize{9}{11}\selectfont #3}}%
  \endgroup}
\newcommand{\FigurePanel}[1]{%
  \FigureSlot{0.32\linewidth}{58pt}{#1}}

\makeatletter
\renewcommand\section{\@startsection{section}{1}{\z@}%
  {-2.5ex plus -.5ex minus -.2ex}{1.2ex plus .2ex}{\normalfont\Large\bfseries}}
\renewcommand\subsection{\@startsection{subsection}{2}{\z@}%
  {-2ex plus -.5ex minus -.2ex}{1ex plus .2ex}{\normalfont\large\bfseries}}
\patchcmd{\@maketitle}{\par\vskip 1.5em}{\par\vskip -0.2em}{}{\PackageError{author-notes}{Title spacing patch failed}{}}
\makeatother
\hypersetup{pdftitle={Not Every Change Matters: Selective Visual Alignment in Multimodal Large Language Models},colorlinks=false,pdfborder={0 0 0}}
\title{\fontsize{14}{16}\selectfont Not Every Change Matters: Selective Visual Alignment\\
in Multimodal Large Language Models}
\name{Gaofei Chen$^{1,2}$\sthanks{Work done during an internship.}, Xi Xiao$^{1,2}$, Zhaohan Meng$^{4,5}$, Yige Wang$^{3}$, Tianyang Wang$^{2,\text{\Letter}}$, Hao Xu$^{5}$, Xiao Wang$^{1,\text{\Letter}}$}

\address{\begin{tabular}{@{}c@{}}$^{1}$ Oak Ridge National Laboratory \quad $^{2}$ University of Alabama at Birmingham \quad $^{3}$ Boston University\\$^{4}$ University of Glasgow \quad $^{5}$ Harvard University\end{tabular}}
\begin{document}
\ninept
\maketitle
\begingroup
\renewcommand{\thefootnote}{\Letter}
\footnotetext[0]{Corresponding authors: wangx2@ornl.gov and tw2@uab.edu.}
\endgroup
\begin{abstract}
Reliable visual grounding starts from the question: it determines which parts
of an image matter to the answer, and therefore whether a given edit should
change that answer at all. A model must respond selectively, changing the
answer when an edit touches the evidence the question depends on and leaving it
alone otherwise. Counterfactual training usually pairs an edited image with an
answer that should change, which lets a model succeed by noticing that the
image was edited rather than by working out what the edit means for the
question. We address this with \textbf{S}elective \textbf{V}isual \textbf{A}lignment, an offline
preference objective for multimodal large language models. SVA crosses each
edit with two questions, so the same edited image must change one answer and
preserve the other. Noticing the edit is then no longer enough. The objective
combines correct-answer supervision with explicit constraints on how
predictions shift across images, rewarding sensitivity to relevant edits and
invariance to irrelevant ones. A matched-data protocol evaluates both behaviors
under unseen editors and unseen rendering or capture processes. SVA turns
selectivity into an explicit learning target while keeping inference to a
single image and a single question. 
\end{abstract}


\suppressfloats[t]
\begin{figure}[t]
\centering
\IfFileExists{figures/teaser.pdf}{%
  \includegraphics[width=\columnwidth]{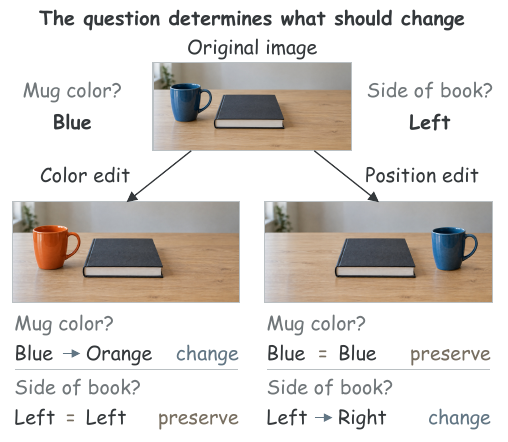}%
}{%
  \FigureSlot{\columnwidth}{132pt}{\textbf{Crossed-question teaser}\\[4pt]
    Original image \quad Color edit \quad Position edit\\[5pt]
    $q_A$: change / preserve \qquad $q_B$: preserve / change}}
\caption{\textbf{Crossed-question supervision.} Each edit changes one answer
and preserves the other. AI-generated scenes with reference answers, not
model predictions.}
\label{fig:teaser}
\end{figure}

\begin{figure*}[t]
\centering
\IfFileExists{figures/method.pdf}{%
  \includegraphics[width=\textwidth]{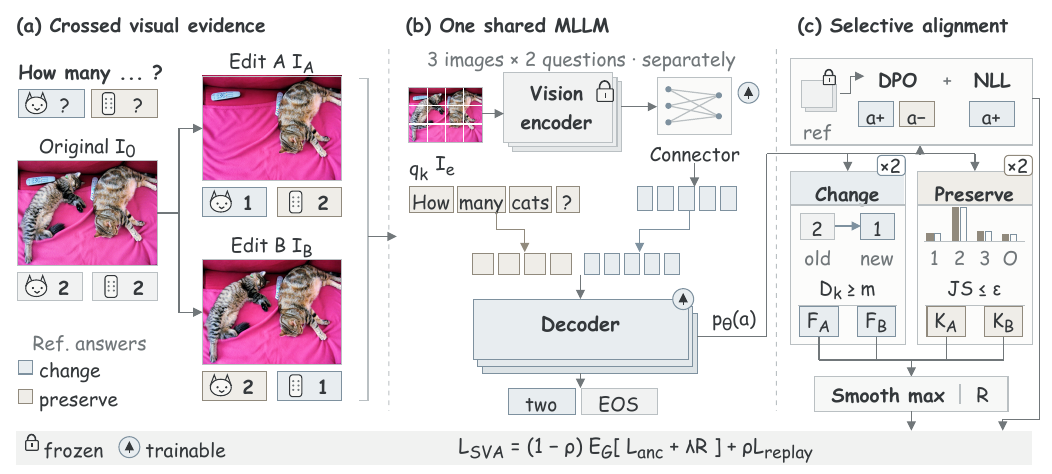}%
}{%
  \FigureSlot{\linewidth}{70pt}{\textbf{Method overview}\\[4pt]
    Crossed groups \quad Joint objective \quad Inference}}
\caption{SVA: (a) crossed groups, (b) separate scoring with a shared MLLM,
and (c) coupled answer, change, and preservation supervision. Outputs are
schematic. Photo: \href{https://www.flickr.com/photos/st3f4n/210383891}{DocChewbacca,
\emph{Cats and remote controllers}},
\href{https://creativecommons.org/licenses/by-sa/2.0/}{CC BY-SA 2.0};
illustrative generated edits retain this license.}
\label{fig:method}
\end{figure*}

\section{Introduction}
\label{sec:introduction}

Multimodal large language models (MLLMs) answer questions about images, but
they routinely describe objects or attributes that are not present, a failure
documented from image captioning to modern
MLLMs~\cite{rohrbach2018chair,li2023pope,huang2023language}.
Reliable visual grounding requires identifying which evidence matters to each
question. For example, recoloring the mug in Fig.~\ref{fig:teaser} should
change its reported color while preserving its reported position relative to
the book. The model must therefore respond selectively: an edit warrants a
different answer only when it changes evidence relevant to the question.

Existing methods strengthen visual grounding by comparing original and altered
visual evidence~\cite{leng2024vcd}. Earlier VQA work synthesized counterfactual training samples by
masking critical image regions or question words~\cite{chen2020css}. VIGIL~\cite{xiao2026vigil}
contrasts predictions with and without visual access, while CFPO~\cite{yu2026cfpo} suppresses
critical visual cues; both encourage dependence on the
image. DeFacto~\cite{xu2025defacto} combines counterfactual and masked
variants to align answers with supporting evidence.
CF-VLM~\cite{zhang2025cfvlm} targets stability under coherent variants and sensitivity to critical
edits. RLHF-V~\cite{yu2024rlhfv} uses fine-grained correctional feedback,
mDPO~\cite{wang2024mdpo} anchors image preferences, and V-DPO~\cite{xie2024vdpo} adds visual guidance to preference
optimization. In these settings, the edited or degraded image is also the one
whose answer should change, leaving edit detection as a shortcut that does not
require resolving what the edit means for the question.
Grounding evaluation likewise examines
whether answers rely on relevant rather than irrelevant image
content~\cite{reich2023fpvg,biten2022let,wang2023amber,li2024improving}.

Selectivity has two sides: sensitivity to label-relevant edits and invariance
to label-preserving ones. A remaining question concerns how these should be
linked during training, rather than assigned to separate images. Standard
Direct Preference Optimization (DPO), for example, ranks answers for a given
input without an explicit constraint between predictions on related
inputs~\cite{rafailov2023dpo}.
Per-input supervision can teach both behaviors, but leaves their relationship
implicit.
We ask whether coupling sensitivity and invariance across questions improves
selective grounding when the training examples and answer labels are held fixed.

To study this question, we introduce \emph{Selective Visual Alignment} (SVA),
an offline preference-learning objective built on crossed questions. Each
training group combines an original image, two independently edited variants,
and two questions. One edit changes the answer to the first question and
preserves the answer to the second; the other reverses these roles.
Because each edited image must change one answer and preserve the other,
detecting that the image was edited cannot by itself determine whether an
answer should change.
SVA supervises the correct answer in all six image--question conditions and
explicitly links predictions across image states. For relevant edits, SVA
encourages a shift in relative support toward the new answer; for unrelated
edits, it penalizes excessive changes in the answer distribution. Larger
relation violations receive greater weight, directing training toward the
requirements the model satisfies least.
All cross-image comparisons occur during training; inference uses one image
and one question, with no additional modules.

Our contributions are threefold. First, we formulate selective visual grounding
through crossed-question groups that expose change and preservation under the
same edit. Second, we develop an objective that couples these relations with
correct-answer supervision. Third, we specify a matched-data evaluation protocol
to isolate the value of this coupling (Table~\ref{tab:main-comparison}). It
requires all six answers to be correct for group success and tests transfer
to a held-out editor family and an independent rendering or capture process.
\begin{table*}[t]
\paperTableSetup
\setlength{\tabcolsep}{2.5pt}
\caption{Matched-data objective comparison (\%, $\uparrow$; mean $\pm$ seed SD).
Bold/underline mark best/second-best within each backbone.
OOD averages Editor and Mechanism GAC$_6$.}
\label{tab:main-comparison}
\centering
\begin{tabular*}{\textwidth}{@{\extracolsep{\fill}}lrrrrrrrr@{}}
\toprule
& & \multicolumn{3}{c}{Unseen editor} & \multicolumn{3}{c}{Independent mechanism} & \\
\cmidrule(lr){3-5}\cmidrule(lr){6-8}
Training objective & ID GAC$_6$ & GAC$_6$ & FCR & KCR & GAC$_6$ & FCR & KCR & OOD \\
\midrule
\pgroup{9}{Qwen2.5-VL-7B-Instruct}
Six-condition SFT & \MeanSD{q_sft_id_gac} & \MeanSD{q_sft_editor_gac} & \MeanSD{q_sft_editor_fcr} & \MeanSD{q_sft_editor_kcr} & \MeanSD{q_sft_mechanism_gac} & \MeanSD{q_sft_mechanism_fcr} & \MeanSD{q_sft_mechanism_kcr} & \MeanSD{q_sft_ood_gac} \\
Vanilla DPO & \MeanSD{q_dpo_id_gac} & \MeanSD{q_dpo_editor_gac} & \MeanSD{q_dpo_editor_fcr} & \MeanSD{q_dpo_editor_kcr} & \MeanSD{q_dpo_mechanism_gac} & \MeanSD{q_dpo_mechanism_fcr} & \MeanSD{q_dpo_mechanism_kcr} & \MeanSD{q_dpo_ood_gac} \\
Anchored DPO & \MeanSD{q_anchor_id_gac} & \MeanSD{q_anchor_editor_gac} & \MeanSD{q_anchor_editor_fcr} & \MeanSD{q_anchor_editor_kcr} & \MeanSD{q_anchor_mechanism_gac} & \MeanSD{q_anchor_mechanism_fcr} & \MeanSD{q_anchor_mechanism_kcr} & \MeanSD{q_anchor_ood_gac} \\
Joint DPO + NLL & \MeanSD{q_joint_id_gac} & \MeanSD{q_joint_editor_gac} & \MeanSD{q_joint_editor_fcr} & \MeanSD{q_joint_editor_kcr} & \MeanSD{q_joint_mechanism_gac} & \MeanSD{q_joint_mechanism_fcr} & \MeanSD{q_joint_mechanism_kcr} & \MeanSD{q_joint_ood_gac} \\
Worst-pair DPO + NLL & \MeanSD{q_worst_id_gac} & \MeanSD{q_worst_editor_gac} & \MeanSD{q_worst_editor_fcr} & \MeanSD{q_worst_editor_kcr} & \MeanSD{q_worst_mechanism_gac} & \MeanSD{q_worst_mechanism_fcr} & \MeanSD{q_worst_mechanism_kcr} & \MeanSD{q_worst_ood_gac} \\
VIGIL-style & \MeanSD{q_vigil_id_gac} & \MeanSD{q_vigil_editor_gac} & \MeanSD{q_vigil_editor_fcr} & \MeanSD{q_vigil_editor_kcr} & \MeanSD{q_vigil_mechanism_gac} & \MeanSD{q_vigil_mechanism_fcr} & \MeanSD{q_vigil_mechanism_kcr} & \MeanSD{q_vigil_ood_gac} \\
VIGIL-style + NLL & \underline{\MeanSD{q_vigil_nll_id_gac}} & \underline{\MeanSD{q_vigil_nll_editor_gac}} & \underline{\MeanSD{q_vigil_nll_editor_fcr}} & \underline{\MeanSD{q_vigil_nll_editor_kcr}} & \underline{\MeanSD{q_vigil_nll_mechanism_gac}} & \underline{\MeanSD{q_vigil_nll_mechanism_fcr}} & \underline{\MeanSD{q_vigil_nll_mechanism_kcr}} & \underline{\MeanSD{q_vigil_nll_ood_gac}} \\
\noalign{\color{blue!8}\hrule height 10.5pt\kern-10.5pt}
SVA (ours) & \textbf{\MeanSD{sva_id_gac}} & \textbf{\MeanSD{sva_editor_gac}} & \textbf{\MeanSD{sva_editor_fcr}} & \textbf{\MeanSD{sva_editor_kcr}} & \textbf{\MeanSD{sva_mechanism_gac}} & \textbf{\MeanSD{sva_mechanism_fcr}} & \textbf{\MeanSD{sva_mechanism_kcr}} & \textbf{\MeanSD{sva_ood_gac}} \\
\pgroup{9}{InternVL3-8B}
Anchored DPO & \MeanSD{i_anchor_id_gac} & \MeanSD{i_anchor_editor_gac} & \MeanSD{i_anchor_editor_fcr} & \MeanSD{i_anchor_editor_kcr} & \MeanSD{i_anchor_mechanism_gac} & \MeanSD{i_anchor_mechanism_fcr} & \MeanSD{i_anchor_mechanism_kcr} & \MeanSD{i_anchor_ood_gac} \\
Worst-pair DPO + NLL & \MeanSD{i_worst_id_gac} & \MeanSD{i_worst_editor_gac} & \MeanSD{i_worst_editor_fcr} & \underline{\MeanSD{i_worst_editor_kcr}} & \MeanSD{i_worst_mechanism_gac} & \MeanSD{i_worst_mechanism_fcr} & \MeanSD{i_worst_mechanism_kcr} & \MeanSD{i_worst_ood_gac} \\
VIGIL-style + NLL & \underline{\MeanSD{i_vigil_nll_id_gac}} & \underline{\MeanSD{i_vigil_nll_editor_gac}} & \underline{\MeanSD{i_vigil_nll_editor_fcr}} & \MeanSD{i_vigil_nll_editor_kcr} & \underline{\MeanSD{i_vigil_nll_mechanism_gac}} & \underline{\MeanSD{i_vigil_nll_mechanism_fcr}} & \underline{\MeanSD{i_vigil_nll_mechanism_kcr}} & \underline{\MeanSD{i_vigil_nll_ood_gac}} \\
\noalign{\color{blue!8}\hrule height 10.5pt\kern-10.5pt}
SVA (ours) & \textbf{\MeanSD{i_sva_id_gac}} & \textbf{\MeanSD{i_sva_editor_gac}} & \textbf{\MeanSD{i_sva_editor_fcr}} & \textbf{\MeanSD{i_sva_editor_kcr}} & \textbf{\MeanSD{i_sva_mechanism_gac}} & \textbf{\MeanSD{i_sva_mechanism_fcr}} & \textbf{\MeanSD{i_sva_mechanism_kcr}} & \textbf{\MeanSD{i_sva_ood_gac}} \\
\bottomrule
\end{tabular*}
\paperTableEndSpace
\end{table*}

\section{Method}
\label{sec:sva}

\subsection{Crossed image--question groups}

SVA supervises and links answers within a group $G$ containing an original
image $I_0$, two independently edited images $I_A,I_B$, and questions $q_A,q_B$
(Fig.~\ref{fig:method}). Edit $A$ changes the answer to $q_A$ and preserves
that to $q_B$; $B$
reverses these roles (Fig.~\ref{fig:teaser}). The six inputs are
$x_c=(I_e,q_k)$, where $c$ indexes the pairs with $e\in\{0,A,B\}$ and
$k\in\{A,B\}$. Each input is scored separately. Human checks validate all six
answers, the four change/preservation relations, and stable target identity.
After scoring normalization, no response may count as correct both before and
after a required change.

\subsection{Correct-answer supervision}

Preference ranking alone need not make a correct answer likely to be
generated, so we add direct supervision. Let $p_\theta$ be the answer
distribution with trainable parameters $\theta$, and $p_{\mathrm{ref}}$ that
of its frozen initial checkpoint. Each $x_c$ pairs a correct short answer
$y_c^+$ with a fixed incorrect answer $y_c^-$. For answer $a$ given $x$,
$\ell_\theta(a\mid x)=\log p_\theta(a\mid x)$ sums full-answer token
log-probabilities, including the end-of-sequence (EOS) token, without length
normalization. Define the preference margin
$d_{\theta,c}=\ell_\theta(y_c^+\mid x_c)-\ell_\theta(y_c^-\mid x_c)$ and its
reference-adjusted value $r_c=d_{\theta,c}-d_{\mathrm{ref},c}$, where
$d_{\mathrm{ref},c}$ uses the same pair and input under $p_{\mathrm{ref}}$.
With $|y_c^+|$ counting tokens including EOS, the per-token negative
log-likelihood is $n_c=-\ell_\theta(y_c^+\mid x_c)/|y_c^+|$. The anchor is
\begin{equation}
\mathcal L_{\mathrm{anc}}(G)=\frac{1}{6}\sum_{c=1}^{6}
\left[\operatorname{softplus}(-\beta r_c)+\eta n_c\right].
\label{eq:sva-anchor}
\end{equation}
$\operatorname{softplus}(z)=\log(1+e^z)$, $\beta>0$ scales the margin,
and $\eta\geq0$ weights correct-answer supervision. Anchored baselines
share the correct-answer term in~\eqref{eq:sva-anchor}, reference model,
pairs, and replay data.


\begin{figure*}[t]
    \centering
    \includegraphics[width=\textwidth]{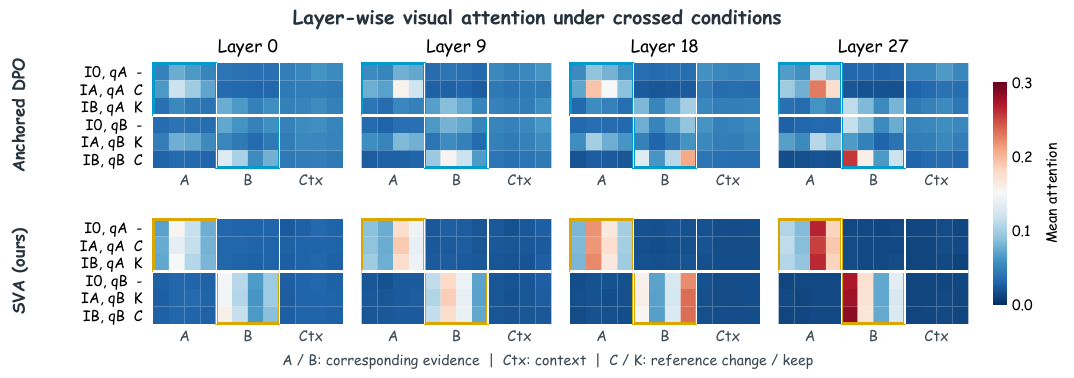}
    \caption{Layer-wise visual attention under crossed conditions.
    Each heatmap contains six independently processed image--question
    conditions; C/K denote reference change/keep requirements.
    Columns represent aligned visual slots for A evidence, B evidence,
    and context. Blue and gold outlines mark question-relevant evidence
    for Anchored DPO and SVA, respectively. Values average attention from the final assistant-prefix query across groups and
    heads, using a shared color scale without renormalizing the visual
    subset.}
    \label{fig:layerwise-visual-attention}
\end{figure*}
\begin{figure*}[t]
\centering
\includegraphics[width=\textwidth]{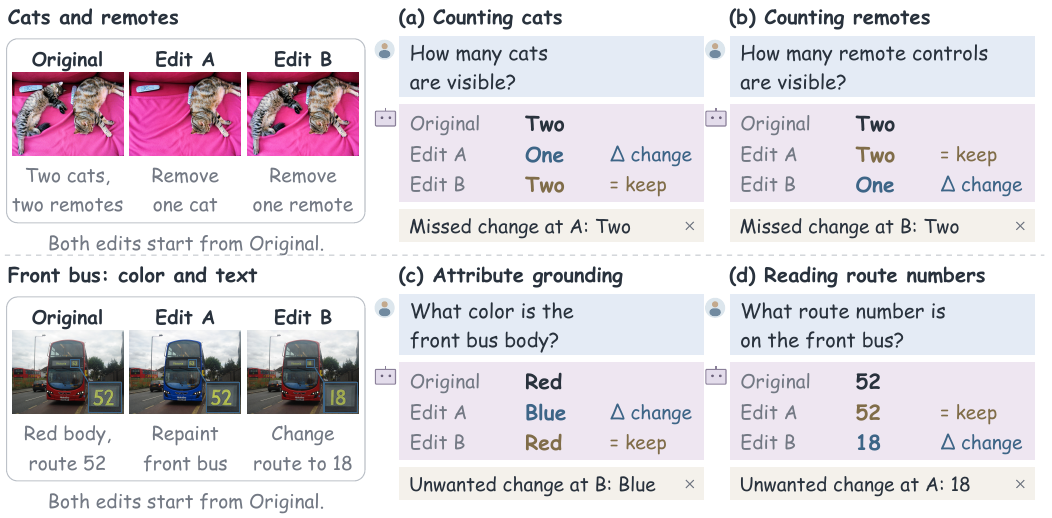}
\caption{Visual reasoning cases. Lavender panels show reference answers;
beige strips show errors.
Each image--question pair is answered separately; insets magnify route numbers.
Photos: \href{https://www.flickr.com/photos/st3f4n/210383891}{DocChewbacca} and
\href{https://www.flickr.com/photos/wltmauc/10112477424/}{Aubrey}, COCO,
\href{https://creativecommons.org/licenses/by-sa/2.0/}{CC BY-SA 2.0}; generated edits retain this license.}
\label{fig:reasoning-cases}
\end{figure*}

\subsection{Selective change and preservation}

Relevant edits should shift support from the original answer $a_k$ to the
new answer $a'_k$. At $x=(I_e,q_k)$, define
$s_{e,k}={\ell_\theta(a_k\mid x)}-{\ell_\theta(a'_k\mid x)}$, keeping the
answer order fixed across images. Then $D_k=s_{0,k}-s_{k,k}$ increases as
support shifts to $a'_k$. Unrelated edits should preserve the answer
distribution; define $\bar A=B$ and $\bar B=A$, so $I_{\bar k}$ is the
unrelated edit for $q_k$.

Each question uses the same ordered inventory across images, covering at least
three answer values. Merge token-identical aliases to obtain $M$ complete
EOS-terminated strings $b_1,\ldots,b_M$. At $(I_e,q_k)$, set
$p_j=p_\theta(b_j\mid I_e,q_k)$ and
$P_{e,k}=(p_1,\ldots,p_M,O)$, where $O=1-\sum_{j=1}^{M}p_j$.
OTHER ($O$) retains all remaining probability, including unlisted valid
wording; candidate probabilities are never renormalized. The penalties are
\begin{equation}
\begin{aligned}
F_k&=\frac{[m-D_k]_+}{m},\\
K_k&=\frac{[\operatorname{JS}(P_{0,k},P_{\bar k,k})-\epsilon]_+}
              {\epsilon}.
\end{aligned}
\label{eq:sva-relations}
\end{equation}
In~\eqref{eq:sva-relations}, $[z]_+=\max(z,0)$; $m>0$ and $\epsilon>0$
specify the required shift and tolerated distribution change. JS denotes
Jensen--Shannon divergence with natural logarithms. Thus $F_k$ penalizes
insufficient change and $K_k$ excessive change, using only the trainable
model. We monitor candidate coverage: dominant OTHER mass may hide meaningful
answer changes despite a small JS.

\begin{figure}[tb]
\centering
\IfFileExists{figures/curves.pdf}{%
  \includegraphics[width=\linewidth]{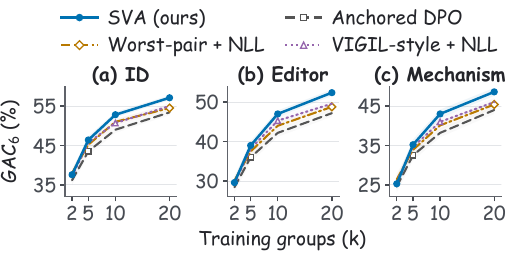}%
}{%
  \FigurePanel{(a) ID\\[4pt]GAC$_6$ vs. groups}\hfill
  \FigurePanel{(b) Editor\\[4pt]GAC$_6$ vs. groups}\hfill
  \FigurePanel{(c) Mechanism\\[4pt]GAC$_6$ vs. groups}}
\caption{Qwen2.5-VL-7B scaling: lines show means;
bands show seed SDs. All y-axes span 28 points.}
\label{fig:curves}
\end{figure}

\subsection{Joint training objective}

A smooth maximum combines the four violations\newline
$\mathbf v(G)=(F_A,F_B,K_A,K_B)$, emphasizing larger ones:
\begin{equation}
\begin{aligned}
\mathcal R(G)&=\tau\log\left[\frac14
                     \sum_{i=1}^{4}\exp(v_i/\tau)\right],\\
\mathcal L_{\mathrm{SVA}}&=(1-\rho)\mathrm E_G[
              \mathcal L_{\mathrm{anc}}(G)+\lambda\mathcal R(G)]
              +\rho\mathcal L_{\mathrm{replay}}.
\end{aligned}
\label{eq:sva-objective}
\end{equation}

In~\eqref{eq:sva-objective}, $\tau>0$ controls this emphasis, $\lambda\geq0$
weights the relational loss, and $\rho\in[0,1]$ weights replay.
$\mathrm E_G$ averages training groups; $\mathcal L_{\mathrm{replay}}$ is
supervised loss on shared instruction data. Cross-image comparisons are
training-only; inference uses one image and one question, without sibling
images, edit instructions, or additional modules.

\section{Experiments}
\label{sec:experiments}

\subsection{Data and implementation}

Training uses \Result{train_groups} human-validated groups covering attributes,
counting, spatial relations, OCR, and charts. Test splits distinguish unseen
scenes (ID), held-out editor families (Editor), and independent rendering or
capture processes (Mechanism); each source family appears in only one split.
Qwen2.5-VL-7B-Instruct~\cite{qwen25vl7bcard} is the primary backbone, and
InternVL3-8B~\cite{internvl3_8bcard} provides a second-backbone check. We
freeze the vision encoder and train the connector and decoder for one epoch on
eight 80-GB GPUs with BF16, a $5\times10^{-7}$ learning rate, and 16 complete
groups plus 24 replay inputs per update. All methods receive six pilot tuning
trials without test access and use three seeds.

\begin{table}[b]
\paperTableSetup
\caption{Qwen ablations (\%, $\uparrow$).
Bold/underline: best/second-best. Ed./Mech.: GAC$_6$;
FCR/KCR: holdout means.}
\label{tab:objective-ablation}
\centering
\begin{tabular*}{\columnwidth}{@{\extracolsep{\fill}}lrrrr@{}}
\toprule
Variant & Ed. & Mech. & FCR & KCR \\
\midrule
\noalign{\color{blue!8}\hrule height 10.5pt\kern-10.5pt}
SVA & \textbf{\Result{sva_editor_gac}} & \textbf{\Result{sva_mechanism_gac}} & \underline{\Result{sva_ood_fcr}} & \underline{\Result{sva_ood_kcr}} \\
w/o flip term & \Result{abl_noflip_editor_gac} & \Result{abl_noflip_mechanism_gac} & \Result{abl_noflip_ood_fcr} & \textbf{\Result{abl_noflip_ood_kcr}} \\
w/o keep term & \Result{abl_nokeep_editor_gac} & \Result{abl_nokeep_mechanism_gac} & \textbf{\Result{abl_nokeep_ood_fcr}} & \Result{abl_nokeep_ood_kcr} \\
w/o NLL anchor & \Result{abl_nonll_editor_gac} & \Result{abl_nonll_mechanism_gac} & \Result{abl_nonll_ood_fcr} & \Result{abl_nonll_ood_kcr} \\
Mean aggregation & \underline{\Result{abl_mean_editor_gac}} & \underline{\Result{abl_mean_mechanism_gac}} & \Result{abl_mean_ood_fcr} & \Result{abl_mean_ood_kcr} \\
Candidate renorm. & \Result{abl_renorm_editor_gac} & \Result{abl_renorm_mechanism_gac} & \Result{abl_renorm_ood_fcr} & \Result{abl_renorm_ood_kcr} \\
\bottomrule
\end{tabular*}
\paperTableEndSpace
\end{table}

\subsection{Matched-data comparison and transfer}

All methods use the same six image--question inputs, correct answers, replay
data, and training exposure; preference-based methods also share fixed
negative answers. Six-condition SFT tests per-input supervised learning,
vanilla DPO tests per-input ranking, and anchored DPO adds correct-answer
supervision. Joint DPO + NLL pools margins across a group, whereas worst-pair
DPO + NLL emphasizes high-loss conditions. VIGIL-style adapts seeing/blind
alignment to the same groups, and its NLL variant shares SVA's correct-answer
term. These controls isolate the roles of anchoring, group aggregation, and
cross-image relations (Table~\ref{tab:main-comparison}). Group all-correct accuracy ($\mathrm{GAC}_6$) counts a group only when all six
answers are correct. Flip and keep correct rates (FCR and KCR) require correct
answers at both endpoints of a relevant or unrelated edit, respectively; each
averages the two relations of its type per group. For each seed, the primary
out-of-distribution (OOD) score averages $\mathrm{GAC}_6$ over Editor and
Mechanism. We report means and seed SDs. Comparisons against anchored DPO,
worst-pair DPO + NLL, and VIGIL-style + NLL use 10,000 paired source-family
bootstrap resamples at fixed seeds with Holm correction. Table~\ref{tab:main-comparison} reports SVA's Qwen OOD $\mathrm{GAC}_6$ of
\Result{sva_ood_gac}\%, compared with \Result{q_vigil_nll_ood_gac}\% for the
strongest Qwen control, VIGIL-style + NLL. The same ranking holds on
InternVL3-8B (\Result{i_sva_ood_gac}\% versus
\Result{i_vigil_nll_ood_gac}\% for the strongest control). All three comparisons are significant after Holm correction ($p<0.05$). Both held-out sets
contribute to this difference. Figure~\ref{fig:curves} traces
$\mathrm{GAC}_6$ as the number of training groups increases.

\subsection{Ablations and diagnostic cases}

Table~\ref{tab:objective-ablation} removes the flip and keep terms separately
to test their roles in sensitivity and preservation. The corresponding FCR
and KCR differences are \Result{delta_flip_fcr} and
\Result{delta_keep_kcr} percentage points, respectively (ablated minus full
SVA). A removed violation is omitted from both the smooth maximum and its
normalization. Other variants remove NLL anchoring, replace the smooth maximum
with mean aggregation, or renormalize candidate probabilities. Fig.~\ref{fig:layerwise-visual-attention} shows that SVA concentrates attention on question-relevant evidence, whereas anchored DPO spreads it across both edits. Fig.~4 illustrates missed and unwanted answer changes made by anchored DPO.

\section{Conclusion}
\label{sec:conclusion}

In this work, we introduced Selective Visual Alignment (SVA) to make the question-dependent effect of an image edit an explicit target for visual grounding. Its crossed-question objective jointly constrains answers that should change and those that should remain stable, alongside correct-answer supervision, while leaving inference unchanged. Under our matched-data protocol, this coupling improves joint correctness on held-out editors and independent rendering or capture processes. More broadly, these results suggest that reliable visual grounding depends not merely on whether a model looks at the image, but on whether it recognizes which visual changes matter to the question. The approach currently assumes validated edits and short answers. In the future, our work will contribute to more robust multimodal reasoning systems.
\clearpage

\section{Compliance with Ethical Standards}
This study did not involve human participants or animals and therefore did not require ethical approval.

\section{Acknowledgment}
The authors have no relevant financial or non-financial interests to disclose.

\def\paperReferenceBreakKey{yu2024rlhfv}
\let\paperOriginalBibitem\bibitem
\def\bibitem#1{\def\paperThisKey{#1}\ifx\paperThisKey\paperReferenceBreakKey\par\vfill\newpage\fi\paperOriginalBibitem{#1}}
\bibliographystyle{IEEEbib}
\bibliography{refs}
\end{document}